\documentclass[letterpaper, 10pt, conference]{IEEEtran}
\IEEEoverridecommandlockouts

\usepackage{cite}
\usepackage{amsmath,amssymb,amsfonts}
\usepackage{graphicx}
\usepackage{booktabs}
\usepackage{xcolor}
\usepackage[hidelinks]{hyperref}
\usepackage[capitalise]{cleveref}

\newcommand{\tmax}{\tau_{\max}}
\newcommand{\Lft}{\mathrm{L}}
\newcommand{\Rgt}{\mathrm{R}}

\begin{document}

\title{\LARGE \bf
Personalized Adaptation of a Simulation-Learned\\
Hip Exoskeleton Controller with Human-in-the-loop Optimization to Improve Gait Symmetry
}

\author{Jakob~Wolf,
        Yifei~Yuan,
        Mariya~Tohfafarosh,
        Ghaith~Androwis,
        and~Xianlian~Zhou%
\thanks{Jakob Wolf, Yifei Yuan, Mariya Huzaifa Tohfafarosh and Xianlian Zhou are with the Department of Biomedical
Engineering, New Jersey Institute of Technology, Newark, NJ 07102, USA
(e-mail: jw768@njit.edu; yy72@njit.edu; mt644@njit.edu; alexzhou@njit.edu).}%
\thanks{Ghaith Androwis is with Kessler Foundation, West Orange, NJ 07052, USA
(e-mail: GAndrowis@kesslerfoundation.org).}%
}

\maketitle

\thispagestyle{empty}
\pagestyle{empty}

\begin{abstract}
Unilateral impairments, such as hemiparesis, often cause asymmetric gait. Hip exoskeletons may mitigate gait asymmetry by providing asymmetric assistance to the paretic and non-paretic limbs. Personalized exoskeleton assistance typically relies on handcrafted torque profiles or simple control laws, tuned manually or by human-in-the-loop optimization. Learning-based controllers trained in musculoskeletal simulation provide adaptive assistance but may underperform in gait conditions not seen during training. We present the first attempt to personalize a simulation-trained bilateral hip exoskeleton controller for asymmetric gait using human-in-the-loop optimization. We introduce a modulation layer that personalizes the learned controller through two interpretable parameters: an impaired-limb torque scaling factor and a timing offset. These are optimized online with Bayesian optimization to minimize the difference in peak hip flexion between limbs. We evaluated the approach with four able-bodied participants walking on a treadmill with experimentally induced gait asymmetry. Within about four minutes, the optimized controller reduced peak hip flexion asymmetry from $13.6^\circ$ in zero-torque mode to $2.9^\circ$. These results demonstrate that a simulation-trained symmetric controller can be efficiently adapted to asymmetric gait through a small number of interpretable parameters, offering a practical approach for personalizing learned exoskeleton policies for rehabilitation applications.
\end{abstract}

\section{Introduction}

Unilateral neuromuscular impairments, most notably post-stroke hemiparesis, lead to asymmetric walking characterized by reduced propulsion and limb advancement on the impaired side and compensatory strategies on the unimpaired side.
Wearable robots have shown promise in restoring symmetric and efficient gait in these populations: soft exosuits improved propulsion and ground clearance after stroke~\cite{awad2017exosuit}, assisted paretic limb advancement~\cite{porciuncula2019hip}, and powered exoskeletons increased self-selected walking speed and step length~\cite{pan2023bilateral}.
A recurring finding is that the two limbs should receive asymmetric assistance; for example, when considering walking speed, bilateral asymmetric assistance between the paretic and non-paretic limbs outperformed symmetric strategies~\cite{pan2023bilateral}.

Most hip exoskeleton controllers used for asymmetric gait generate assistance from a parameterized profile or control law. Examples include gait-phase-based torque profiles defined by peak magnitude and timing~\cite{pan2023bilateral}, and delayed output feedback control (DOFC), in which torque is proportional to a delayed inter-limb hip-angle signal with a feedback gain and a time delay~\cite{lim2019dofc, lim2023parametric}.
The impaired-limb magnitude and timing parameters are then chosen by clinicians or experimenters~\cite{porciuncula2019hip}, by sweeping a small grid of conditions~\cite{pan2023bilateral}, or automatically through human-in-the-loop (HIL) optimization.
HIL optimization was originally developed to minimize metabolic cost~\cite{zhang2017hilo, ding2018hilo, slade2022personalizing}, and has more recently been adapted to symmetry-oriented objectives: Zhang \emph{et al.} tuned the gain and delay of a DOFC controller on the impaired hip with policy-iteration reinforcement learning to reach a target range-of-motion symmetry~\cite{zhang2023symmetry, zhang2024taskindependent}; Qian \emph{et al.} combined an assist-as-needed hip controller with Bayesian optimization (BO) to correct spatial and temporal asymmetry~\cite{qian2025aan}; and Zhuang \emph{et al.} used BO of bilateral ankle-exoskeleton assistance to restore symmetry under unilateral loading~\cite{zhuang2025asymload}.

In parallel, data-driven controllers have enabled continuous, activity-agnostic assistance by estimating biological joint moments~\cite{molinaro2024unified, molinaro2024taskagnostic} or by learning policies in musculoskeletal simulation and transferring them to hardware~\cite{luo2024experiment, yuan2026smat, yuan2026uniexo}.
Our recent work, UniExo~\cite{yuan2026uniexo}, co-adapted a bilateral hip exoskeleton policy with a unified multi-skill musculoskeletal human policy via multi-agent reinforcement learning (MARL), yielding a single controller that assists walking, turning, running, and backward walking on hardware without mode switching.
Such policies are trained on able-bodied, approximately symmetric gait; UniExo in particular evaluates each leg with shared network weights, and therefore responds symmetrically to symmetric kinematics.
When the wearer's two limbs have different dynamics and needs due to gait asymmetry, a control policy trained on healthy gait cannot provide optimal assistance to correct asymmetry, and retraining the policy for each individual impairment in simulation is costly and requires a faithful model of that impairment~\cite{yuan2026asym}.

We propose to bridge these two lines of work by treating the learned policy as a fixed, expressive ``base'' assistance generator and personalizing only its output through two interpretable parameters that mirror those tuned in conventional controllers: an impaired-limb torque scaling factor and an impaired-limb time delay.
The main contributions of this paper are:
\begin{enumerate}
  \item A torque modulation layer that personalizes a frozen, simulation-trained bilateral hip exoskeleton policy to asymmetric gait by providing different torque magnitudes and delays for the impaired and non-impaired legs.
  \item An online optimization procedure that automatically identifies optimal scaling and delay parameters for the impaired limb using an asymmetry-based cost computed from onboard IMUs.
  \item A pilot evaluation in four able-bodied participants with induced asymmetry, in which optimization converged in about four minutes and reduced the left–right difference in peak
hip flexion from  $14.5^\circ$ to $2.9^\circ$.
\end{enumerate}

\section{Methods}

The control framework combines a reinforcement learning based controller with online optimization, as shown in Fig.~\ref{fig:framework} and detailed below.

\subsection{Base Controller: UniExo}
\label{sec:uniexo}
We use the UniExo hip controller~\cite{yuan2026uniexo} as the base policy without modification and summarize only the aspects relevant to this work.
The policy $\pi_\theta$ was trained in MuJoCo with the 80-muscle MyoLeg model~\cite{caggiano2022myosuite} coupled to a model of our hip exoskeleton: it was first trained to predict the sagittal hip moment from hip kinematics and then co-adapted with a multi-skill musculoskeletal human policy through multi-agent reinforcement learning with a shared critic.
At each control step, the observation for leg $i \in \{\Lft, \Rgt\}$, $o_i(t)$, consists of a 300\,ms history of bilateral hip angles and angular velocities, ordered with leg $i$ first, together with each leg's mean absolute angular velocity over the window. The same network is evaluated once per leg with shared weights, so both legs are assisted by the same policy, and symmetric gait results in symmetric assistance profiles. The policy outputs a normalized torque
\begin{equation}
  a_i(t) = \pi_\theta\big(o_i(t)\big),
  \label{eq:policy}
\end{equation}
which is converted to the commanded torque $\tau_i(t) = \mathcal{F}\big(\tmax\, a_i(t)\big)$, where $\mathcal{F}$ denotes a 6\,Hz low-pass filter.

\subsection{Impaired-Limb Scaling and Delay Adaptation}
\label{sec:adapt}
For the non-impaired limb (left side in this study), we used a fixed $\tau_{max}$ = 5 N$\cdot$m to produce the commanded torque $\tau_L(t)$, which stays below 5 N$\cdot$m since the network predicts submaximal values ($a_L(t)<1$).
For the impaired limb (right side), we used a scaling factor ($s$) and a time delay ($\Delta t$) to modulate the commanded torque $\tau_i(t)$. The torques applied to the two limbs are:
\begin{equation}
\begin{aligned}
\tau_L(t) &= \mathcal{F}\left(\tau_{\max}\,a_L(t)\right),\\
\tau_R(t) &= \mathcal{F}\left(s\,\tau_{\max}\,a_R(t-\Delta t_p)\right),\\
\Delta t_p &=
\begin{cases}
\Delta t, & \Delta t \geq 0,\\
T_{\text{cycle}}+\Delta t, & \Delta t < 0.
\end{cases}
\end{aligned}
\end{equation}
where $T_{\text{cycle}}$ is the median duration of up to the 20 most recent valid gait cycles, each measured between consecutive peaks in hip flexion of the healthy leg. The delay $\Delta t$ ranged from -200 ms to +200 ms. Negative values of $\Delta t$ are converted to positive values of $\Delta t_p$ by adding one gait cycle. This strategy uses the periodicity of gait kinematics to effectively advance assistance when a negative delay is selected, rather than predicting future kinematics.

To determine the range of $s$, we approximately enforced a torque limit of 15 N$\cdot$m for the assistance on the impaired side. First, the controller finds the peak torque of the impaired leg during the first five gait cycles with $s=1$ ($\tau_{R,\mathrm{peak}}$) and then solves for the maximum scaling factor using $s_{\max} = 15~\mathrm{N m}/\tau_{R,\mathrm{peak}}$. The search range is then set to $s \in [1, s_{\max}]$.

\subsection{Bayesian Optimization}
\label{sec:tuning}
We used BO to find personalized scaling and delay adaptations for the impaired leg. BO was selected for its ability to rapidly identify optimal parameters for a given objective function \cite{kim2017humanloop}. This method balances exploration and exploitation to reduce the likelihood of settling on a suboptimal local minimum. The optimized parameters were $s$ and $\Delta t$, and the objective was to minimize the difference between peak left and right hip flexion:
\begin{equation}
\Delta\theta_{\text{peak}} = \left| \theta_{\text{peak}}^{\text{L}} - \theta_{\text{peak}}^{\text{R}} \right|
\label{eq:peak_asymmetry}
\end{equation}
\par
The BO algorithm first performs a grid search to evaluate nine evenly distributed points in the two-dimensional parameter space. These points were predetermined and tested in random order. After the grid search, subsequent points were chosen by the Bayesian optimizer. Each iteration consisted of eight strides. Only the last five strides were used to evaluate the objective, allowing participants to adapt to the new parameters during the first three strides. The search required a minimum of 15 iterations and allowed a maximum of 50 iterations, including the initial nine grid evaluations. Convergence required eight consecutive estimated best values to fall within 5\% of each other. Once convergence was reached, the final estimated best scaling and delay parameters were held fixed for a 2-minute verification phase to assess peak hip flexion symmetry.

\begin{figure}[t]
  \centering
  \includegraphics[width=\columnwidth]{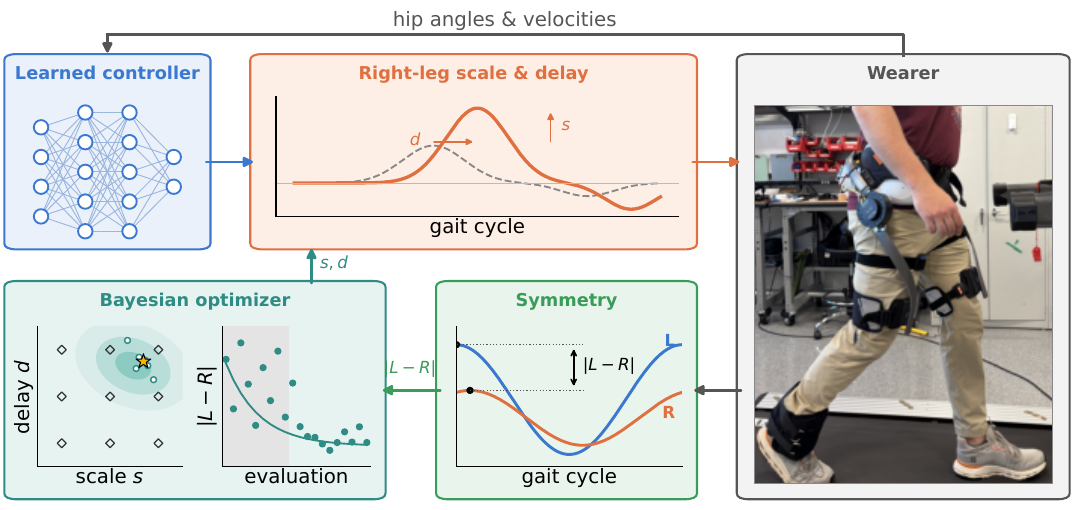}
  \caption{Overview of the personalization framework. A frozen, simulation-trained policy computes hip assistance from bilateral hip kinematics; the right (impaired) leg's torque is scaled by $s$ and delayed by $\Delta{t}$. The difference between left and right peak hip flexion, $\Delta\theta_{\text{peak}}$, is passed to a Bayesian optimizer, which selects the next $(s, d)$ until convergence.}
  \label{fig:framework}
\end{figure}

\subsection{Hardware}
Experiments used the bilateral hip exoskeleton described in~\cite{yuan2026uniexo} (4.23\,kg) with one active sagittal degree of freedom per side driven by MyActuator X8-25 motors (25\,N$\cdot$m peak) on separate CAN buses, and a passive abduction/adduction joint, as shown in Fig. \ref{fig:framework}.
Hip kinematics were measured by pelvis and thigh IMUs (LPMS-B2), and the policy, tuning loop, and optimizer ran on a Raspberry Pi~5 at 100 Hz.

\subsection{Induced Gait Asymmetry}
\label{sec:asym}
To emulate the unilateral limb impairment of hemiparetic gait in able-bodied participants, we attached a 4.5\,kg (10\,lb) mass to the right shank just above the ankle.
Unilateral distal loading is a well-established method for inducing gait asymmetry: masses of approximately 2\,kg already alter swing-phase hip and knee kinematics~\cite{noble2006adaptation} and produce immediate stance and swing time asymmetries~\cite{smith2007walking, nessler2015sidebyside}.
We used a larger mass and instructed participants to allow the loaded leg to swing as passively as possible.
This combination is intended to reproduce two key features of hemiparetic gait: increased effective limb inertia and reduced compensatory hip flexor effort on one side while the left limb remains unimpaired.

\subsection{Participants and Protocol}
Four able-bodied adults (3 male/1 female; age 30.8 $\pm$ 8.8 years; height 173 $\pm$ 9.2 cm; body mass 78.8 $\pm$ 11.5 kg) without any neurological disorders participated in this study. The study received IRB approval (Protocol No.~2305033091R003), and all participants provided written informed consent.
All trials were performed on a treadmill at 0.67\,m/s (1.5\,mph) with the ankle load attached, under four conditions in a fixed order. Participants first walked without the exoskeleton (\textbf{NE}) and then with the exoskeleton in zero-torque mode (\textbf{ZT}); both conditions served as asymmetric baselines. Participants then walked while online Bayesian optimization (\textbf{BO-O}, Section~\ref{sec:tuning}) ran until convergence. This was immediately followed by a verification phase (\textbf{BO-V}) in which the best parameter set identified during BO-O was held fixed. NE, ZT and BO-V each lasted 2\,min. Sensors were recalibrated in between the NE, ZT and BO conditions allowing about one minute rest for subjects.

\subsection{Outcome Measures and Statistics}
Primary outcomes were the absolute difference between mean left and right peak hip flexion angles, $\Delta\theta_{\text{peak}}$, compared between NE, ZT and BO-V, and the time to convergence. Secondary outcomes were the identified parameters, per-limb peak hip flexion values, per-limb hip kinematics, and each participant's torque and power profiles during BO-V. Given the pilot nature of this study, outcomes are reported descriptively (mean $\pm$ SD, range and per-participant values).

\section{Results}

\subsection{Effect of the Unilateral Load}
With the ankle load and no exoskeleton (NE), all four participants walked with a lower peak hip flexion on the loaded (right) side. The left limb reached $36.4 \pm 6.2^\circ$ compared with $21.9 \pm 9.9^\circ$ on the right, a left--right difference of $14.5 \pm 5.0^\circ$ (range $10.0$--$21.4^\circ$; Table~\ref{tab:symmetry}). Wearing the exoskeleton in zero-torque mode (ZT) did not appreciably change this asymmetry: peak flexion was $31.6 \pm 4.4^\circ$ (left) and $18.0 \pm 8.9^\circ$ (right), giving $\Delta\theta_{\text{peak}} = 13.6 \pm 5.5^\circ$. In both the NE and ZT conditions the left limb flexed more than the right in every participant.

\subsection{Optimization Convergence and Identified Parameters}
The optimizer met its convergence criterion in every participant, after $20.5 \pm 3.1$ evaluations (range 17--24). These comprised the 9 grid evaluations and $11.5 \pm 3.1$ Bayesian evaluations (Table~\ref{tab:params}). The optimization took $4.0 \pm 0.9$\,min from the first evaluation to convergence (range $2.8$--$4.9$\,min; Table~\ref{tab:params}), or $4.2 \pm 0.9$\,min including the initial stride calibration and untuned baseline.

\begin{figure}[t]
  \centering
  \includegraphics[width=\columnwidth]{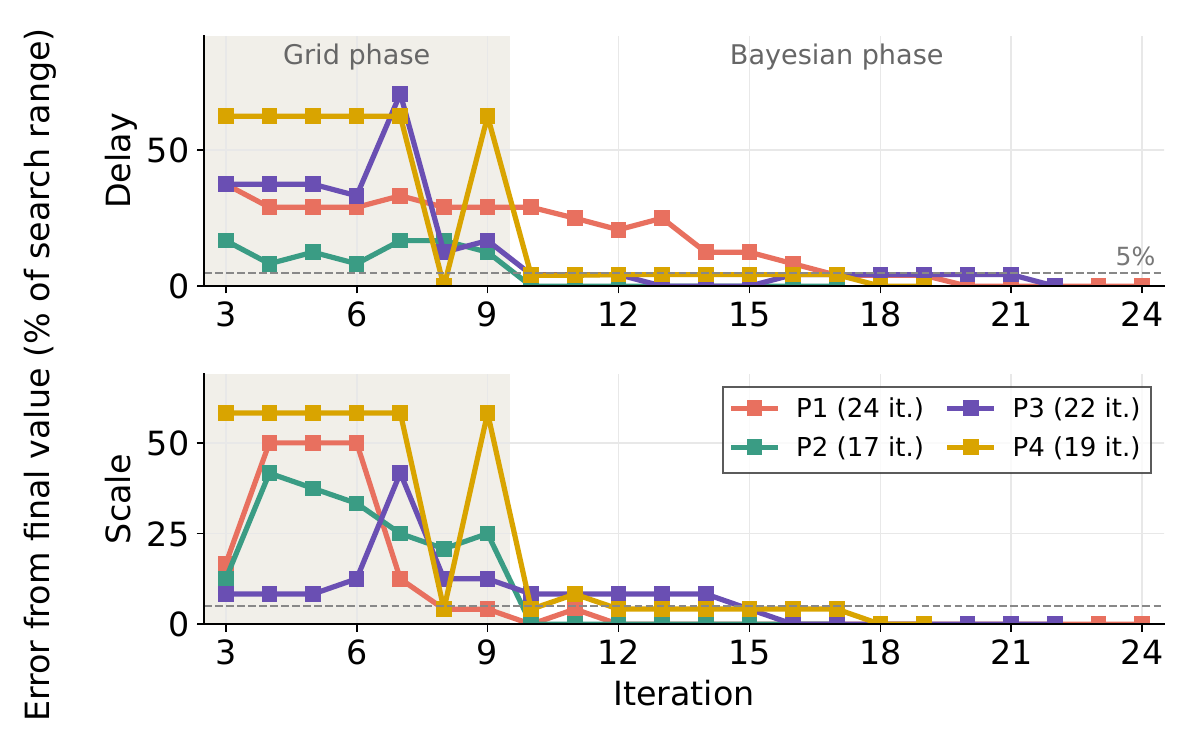}
  \caption{Convergence of the optimizer's estimated best right delay (top) and right torque scale (bottom) toward the final converged value, expressed as error as a percentage of each participant's search range. Iterations 1--2 are omitted because no estimate exists until three points have been evaluated. The shaded region is the randomized $3\times3$ grid phase; the dashed line marks 5\%. The legend gives the total number of evaluations to convergence.}
  \label{fig:convergence}
\end{figure}

Fig.~\ref{fig:convergence} shows the optimizer's estimated best scale and delay, expressed as the distance from the final value as a percentage of the search range. For P2--P4, both estimates were within 9\% of their final values by the first Bayesian evaluation (iteration 10) and stayed there. For P1, the scale settled during the grid search phase (within 5\% from iteration 8), but the delay stayed 21--29\% (84--116~ms) from its final value through iteration 13 before narrowing gradually. Across both parameters, the estimate entered and stayed within the 5\% band at iteration $13.5 \pm 3.1$ (range 10--17). In every participant, the search stopped at the eighth consecutive estimate after entering this band.

\begin{figure}[t]
  \centering
  \includegraphics[width=\columnwidth]{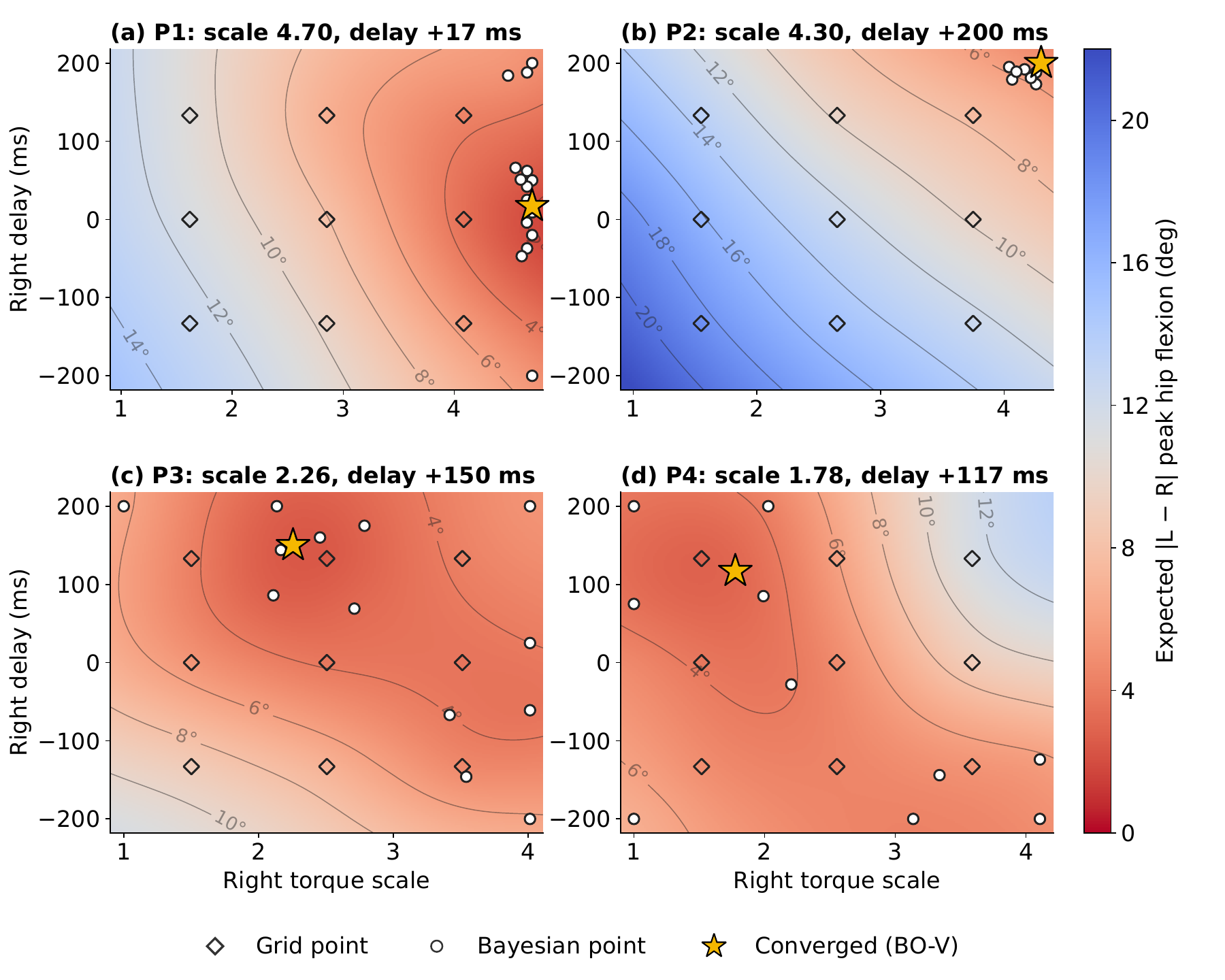}
  \caption{Expected peak-hip-flexion asymmetry $\Delta\theta_{\text{peak}}$ over the right-limb scale $\times$ delay search space for each participant (P1--P4). The surface is a smoothed thin-plate spline fit to all evaluations. Regions far from evaluated points are extrapolated.}
  \label{fig:heatmaps}
\end{figure}

The identified parameters differed considerably between participants (Table~\ref{tab:params}, Fig.~\ref{fig:heatmaps}). The right torque scale ranged from $1.78$ to $4.70$ ($3.26 \pm 1.46$), corresponding to commanded right peak torques of $7.2$--$14.9$\,N$\cdot$m. The right delay ranged from $+17$ to $+200$\,ms ($121 \pm 77$\,ms). All four optimal delays were positive; no participant benefited from a negative delay for the right-leg assistance. P1 and P2 required the largest available scale: P1 converged at the upper scale bound ($s_\mathrm{max} = 4.70$), and P2 converged at the corner of the search space ($s_\mathrm{max} = 4.30$, $+200$\,ms). P3 and P4 reached their lowest asymmetry with roughly half the available torque.

The expected-asymmetry surfaces show different landscapes (Fig.~\ref{fig:heatmaps}). P1's surface varied mainly with scale, with a broad low-asymmetry ridge at high scale across a wide range of delays. P2's asymmetry decreased monotonically toward high scale and long delay, and its minimum may lie outside the tested range. P3 and P4 had a low-asymmetry basin at moderate scale and positive delay, and their asymmetry increased again at the highest scales.

\begin{table}[t]
  \caption{Peak Hip Flexion and Symmetry (Mean $\pm$ SD, $n=4$)}
  \label{tab:symmetry}
  \centering
  \begin{tabular}{lccc}
    \toprule
    Metric & NE & ZT & BO-V \\
    \midrule
    Left peak flexion ($^\circ$)  & $36.4 \pm 6.2$ & $31.6 \pm 4.4$ & $34.1 \pm 7.1$ \\
    Right peak flexion ($^\circ$) & $21.9 \pm 9.9$ & $18.0 \pm 8.9$ & $34.0 \pm 8.4$ \\
    $\Delta\theta_{\text{peak}}$ ($^\circ$)            & $14.5 \pm 5.0$ & $13.6 \pm 5.5$ & $2.9 \pm 1.8^{*\dagger}$ \\
    \bottomrule
  \end{tabular}
  \\[2pt]
  {\footnotesize $\Delta\theta_{\text{peak}}$: mean across participants of each participant's absolute difference between mean left and right peak hip flexion; $0^\circ$ = perfect symmetry.}
\end{table}

\begin{table}[t]
  \caption{Converged Right-Limb Parameters and Convergence}
  \label{tab:params}
  \centering
  \setlength{\tabcolsep}{3.5pt}
  \resizebox{\columnwidth}{!}{%
  \begin{tabular}{lccccccc}
    \toprule
    Part. & $s_\mathrm{max}$ & $s^\star_\mathrm{R}$ & $d^\star_\mathrm{R}$ (ms) & $\tau_\mathrm{R,peak}$ (N$\cdot$m) & Iter. & Time (min) & $\Delta\theta_{\mathrm{peak,\,BO\text{-}V}}$ ($^\circ$) \\
    \midrule
    P1 & 4.70 & 4.70 & $+17$  & 14.9 & 24 & 4.9 & 0.7 \\
    P2 & 4.30 & 4.30 & $+200$ & 14.0 & 17 & 4.1 & 3.7 \\
    P3 & 4.01 & 2.26 & $+150$ &  8.4 & 22 & 4.1 & 4.8 \\
    P4 & 4.11 & 1.78 & $+117$ &  7.2 & 19 & 2.8 & 2.2 \\
    \midrule
    Mean $\pm$ SD & -- & $3.26 \pm 1.46$ & $+121 \pm 77$ & $11.1 \pm 3.9$ & $20.5 \pm 3.1$ & $4.0 \pm 0.9$ & $2.9 \pm 1.8$ \\
    \bottomrule
  \end{tabular}}
  \\[2pt]
  {\footnotesize $s_\mathrm{max}$: upper bound of the right torque-scale search range; $s^\star_\mathrm{R}$, $d^\star_\mathrm{R}$: converged right torque scale and right delay; $\tau_\mathrm{R,peak}$: right peak exoskeleton torque at the converged setting; Iter.: evaluations to convergence, including the 9 grid evaluations; Time: duration from the first evaluation to convergence; $\Delta\theta_{\mathrm{peak,\,BO\text{-}V}}$: mean of each participant's absolute difference between mean left and right peak hip flexion during BO-V.}
\end{table}

\subsection{Gait Symmetry}
\begin{figure}[t]
  \centering
  \includegraphics[width=\columnwidth]{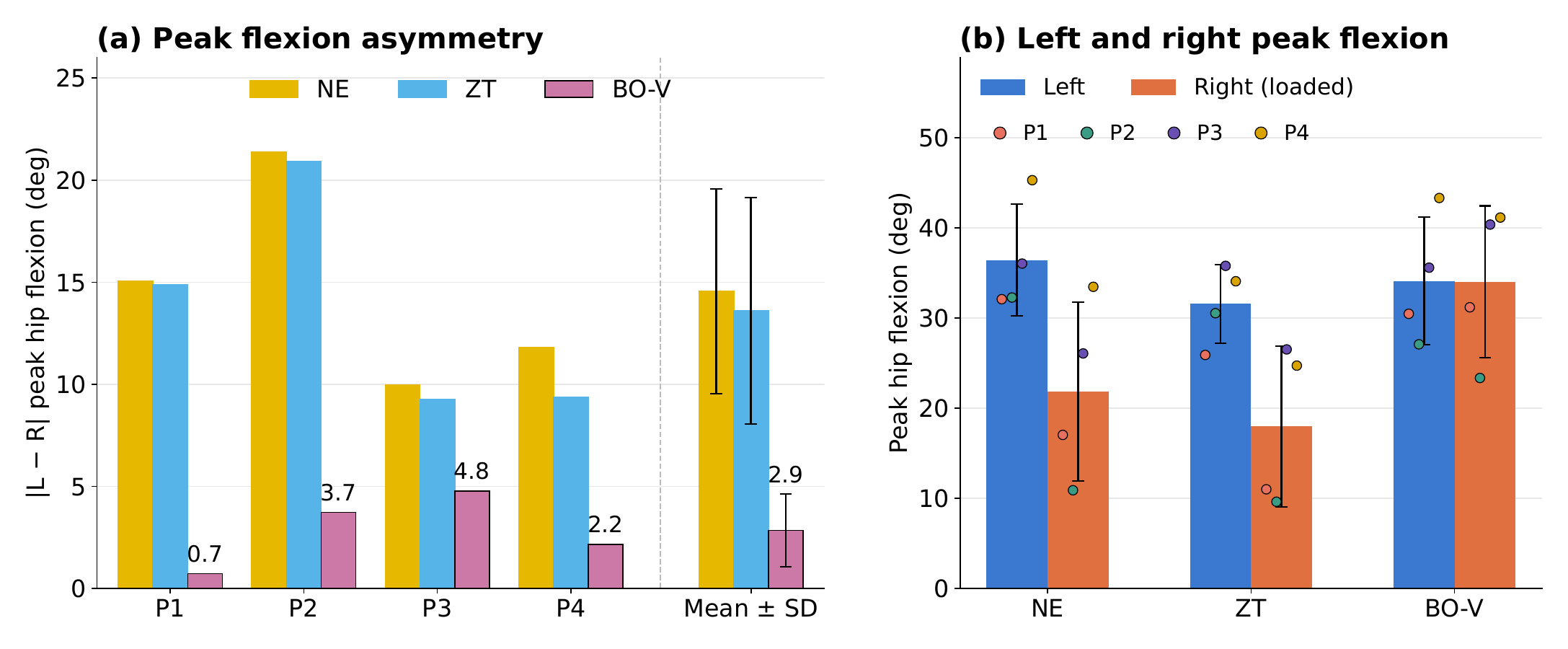}
  \caption{(a) Peak hip flexion asymmetry $\Delta\theta_{\text{peak}}$ per participant under NE, ZT and BO-V. (b) Group mean $\pm$ SD for peak flexion angle split by leg; dots are individual participants.}
  \label{fig:symmetry}
\end{figure}

Holding the converged parameters for the 2-min verification phase (BO-V) reduced peak-hip-flexion asymmetry in every participant (Fig.~\ref{fig:symmetry}, Table~\ref{tab:symmetry}). The mean $\Delta\theta_{\text{peak}}$ fell from $14.5 \pm 5.0^\circ$ (NE) and $13.6 \pm 5.5^\circ$ (ZT) to $2.9 \pm 1.8^\circ$. The mean paired reductions relative to NE and ZT were $11.7^\circ$ and $10.8^\circ$, respectively. Per participant, this corresponds to a $52$--$95\%$ reduction relative to NE (mean $78\%$) and a $48$--$95\%$ reduction relative to ZT (mean $76\%$). The improvement came almost entirely from the loaded limb. Right peak flexion increased by a mean of $12.1^\circ$ from NE to BO-V. Left peak flexion changed by a mean of only $-2.3^\circ$.

\begin{figure}[t]
  \centering
  \includegraphics[width=\columnwidth]{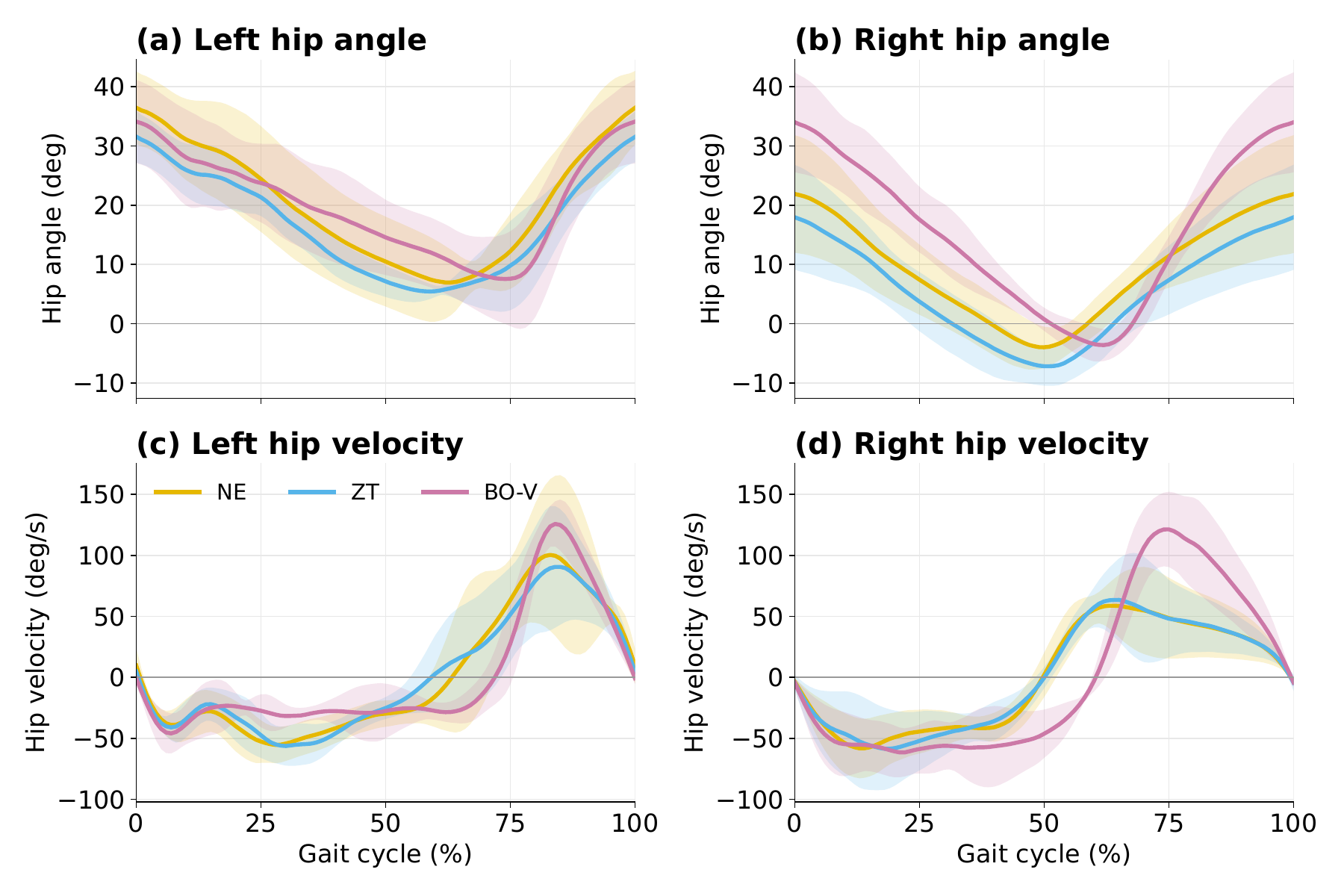}
  \caption{Hip kinematics over the gait cycle. Group-mean hip kinematics over the gait cycle without the exoskeleton (NE), in zero-torque mode (ZT) and during verification of the personalized setting (BO-V). The left and right hips correspond to the healthy and impaired legs, respectively.}
  \label{fig:angleVelo}
\end{figure}

The participant-specific BO-V mean difference $\Delta\theta_{\text{peak}}$ was $0.7$, $3.7$, $4.8$ and $2.2^\circ$ for P1--P4 (Fig.~\ref{fig:symmetry}a). P1 and P3 slightly over-corrected, with the loaded limb flexing more than the unloaded limb, while P2 and P4 retained a small deficit. Changes in hip angles and velocities over the gait cycle between conditions are shown in Fig.~\ref{fig:angleVelo}.

\subsection{Exoskeleton Torque and Power During BO-V}
\begin{figure}[t]
  \centering
  \includegraphics[width=\columnwidth]{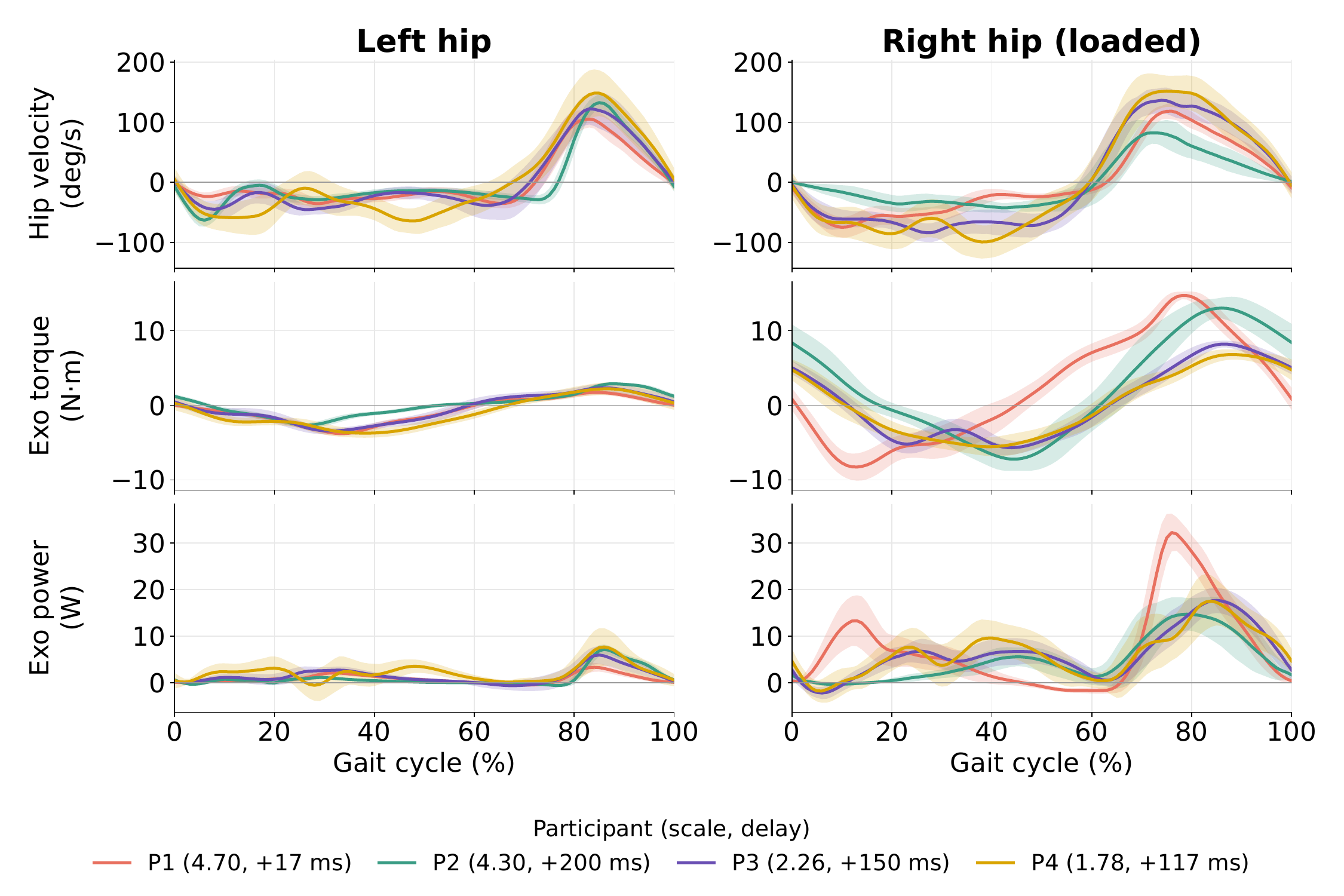}
  \caption{Hip velocity, exoskeleton torque and power during BO-V for the left and right (loaded) hips, from peak flexion (0\%) to the next peak flexion of the same leg. Lines: participant mean $\pm$ SD across cycles; legend gives converged scale and delay. Positive values denote flexion and positive exoskeleton work.}
  \label{fig:verify_power}
\end{figure}

Fig.~\ref{fig:verify_power} shows hip velocity, exoskeleton torque and power during BO-V for all four participants. The right (loaded) hip received much more assistance than the left. Its peak flexion torque was 6.8--14.7~N$\cdot$m, compared with 1.7--2.9~N$\cdot$m on the left, and its peak power was 14.7--32.3~W, compared with 3.3--7.7~W on the left. Right-leg assistance torque followed the converged scale: P1 and P2 (scales 4.70 and 4.30) reached 14.7 and 13.0~N$\cdot$m, while P3 and P4 (2.26 and 1.78) reached 8.2 and 6.8~N$\cdot$m. P1, who had the shortest delay (+17~ms), peaked earliest and also produced the largest peak power among all participants (32.3~W). Right-hip peak flexion velocity (82--152~deg/s) occurred at 73--76\% of the cycle, earlier than the left-hip peak at 83--85\% (105--149~deg/s).

\section{Discussion}

This pilot study examined whether a frozen, simulation-trained bilateral hip exoskeleton policy could be personalized to asymmetric gait by tuning only the magnitude and timing of its output on the impaired limb. In four able-bodied participants with an induced unilateral impairment, Bayesian optimization of a right-limb torque scale and delay converged in about four minutes in every participant. Holding the converged setting reduced the left--right difference in peak hip flexion from $14.5^\circ$ (NE) to $2.9^\circ$ (BO-V). The settings that achieved this differed between participants.

\subsection{Personalizing a Learned Controller Through Torque Modulation}
The UniExo policy evaluates both legs with shared weights and therefore has no internal mechanism to correct asymmetry on its own~\cite{yuan2026uniexo}. Our results suggest that this limitation can be addressed without retraining the model with additional data. The policy already produces a kinematics-based assistance profile, and asymmetry correction mainly calls for per-limb changes in magnitude and timing, the same quantities that conventional asymmetric controllers tune~\cite{pan2023bilateral,lim2019dofc,zhang2023symmetry}. We therefore used the existing assistance profile and a two-dimensional search over the impaired limb's scale and delay parameters to reduce peak hip flexion asymmetry, while leaving assistance to the unimpaired limb unchanged.

The correction of asymmetry came almost entirely from the loaded limb. Its peak flexion rose by $12.1^\circ$, whereas peak flexion of the unloaded limb changed minimally. This distinction matters for rehabilitation. Symmetry can in principle be achieved by reducing the motion of the healthy limb, but here it was achieved by increasing the motion of the impaired limb, which is the clinically desirable direction. When both limbs are impaired to different degrees, scale and delay parameters could be optimized for both legs using an objective aimed at achieving a healthy gait pattern.

\subsection{Interpretation of the Identified Parameters}
The converged parameters spanned more than a factor of two in scale (1.78--4.70), corresponding to torques of 7.2--14.9~N$\cdot$m, and nearly 200\,ms in delay ($+17$ to $+200$\,ms). No single fixed setting would have suited all participants: P3 and P4 reached their lowest asymmetry with roughly half the available torque, with the asymmetry worsening at the highest scales (Fig.~\ref{fig:heatmaps}). This variability supports the premise that impaired-limb assistance must be individualized.

The scale requirement appeared to follow the severity of the NE asymmetry. The two participants with the largest NE asymmetry (P2: $21.4^\circ$; P1: $15.1^\circ$) converged at the upper scale bound, whereas the two with smaller asymmetry (P3: $10.0^\circ$; P4: $11.8^\circ$) required much less torque. With four participants, this pattern is descriptive only, but it is consistent with the idea that the needed assistance scales with the deficit. If confirmed with a larger cohort, the severity of the deficit could be used to set the initial search region, thus reducing convergence time.

All four optimal delays were positive: in no participant did a negative delay help the impaired-limb assistance reduce asymmetry. A positive delay shifts the policy's flexion torque later in the gait cycle of the loaded limb. Positive delays resulted in positive power occurring, on average, at 85\% of the gait cycle, with minimal negative power for all participants. Testing more participants and examining the effects of negative delays on power may support restricting the search to positive delays, further reducing convergence time.

\subsection{Convergence}
The search converged after $20.5 \pm 3.1$ evaluations, corresponding to about $4.0$\,min of walking including the nine grid evaluations. This is comparable to previous symmetry-oriented human-in-the-loop approaches with conventional controllers, which reported convergence in the 2--6\,min range~\cite{zhang2023symmetry, qian2025aan, zhuang2025asymload}. Despite differences in device, objective, number of parameters, and convergence criteria, our results show that the HIL optimization technique can personalize assistance from a complex neural network--based controller within a short time. In three of the four participants, the optimizer's estimated best values for both scale and delay were already within $9\%$ of their final values when the first Bayesian evaluation occurred, suggesting that the $3\times3$ grid gave a useful initial picture of the search space. In those participants, a shorter search may have reached a similar setting. Although the optimizer quickly identified P1's optimal scale, additional delay values needed to be tested before the delay estimate converged (Fig.~\ref{fig:convergence}).

\subsection{Delay Shapes Exoskeleton Power Delivery}
Delay had a substantial effect on exoskeleton power output. Although P1 and P2 had similar peak torque outputs (14.7 vs.\ 13.0~N$\cdot$m), P2 received approximately half the peak power of P1. This difference likely reflects their different delays. P2's large delay (+200~ms) placed peak torque after peak flexion velocity, whereas P1's short delay aligned the two. These results suggest that delay alone can substantially influence mechanical power delivery while still achieving the same objective.

\subsection{Limitations and Future Work}
This study has several limitations. First, only four participants were tested. Second, asymmetry was induced with an ankle mass but it did not reproduce other factors of hemiparetic gait, such as weakness, spasticity, sensory deficits, and altered motor control.
Additionally, symmetry was assessed only through peak hip flexion at one walking speed (0.67\,m/s). Improved peak hip flexion symmetry does not necessarily imply improved symmetry in propulsion, step length, or stance time. Future evaluations should assess these complementary outcomes to determine whether the observed changes extend to broader gait function. Lastly, two participants converged at the boundary of the search space, so their true optimum may lie outside the tested range. 
The next steps are to conduct these experiments with a larger cohort and then validate the approach in individuals with hemiparesis. A larger cohort would also support more confident selection of search ranges and starting points for delay and scale, potentially decreasing convergence time. Additionally, the search bounds or torque cap may be widened since some participants converged at the maximum torque scale which would assist in finding an appropriate scale range.
Future work could also explore other objectives based on gait symmetry. Peak hip flexion symmetry is not necessarily the clinical goal for every patient.
Lastly, running simulations with impaired musculoskeletal models~\cite{yuan2026asym} could predict promising scale and delay settings, giving the optimizer a better starting point and shortening the search further.

\section{Conclusion}
We presented, to our knowledge, the first attempt to personalize a simulation-learned hip exoskeleton control policy to correct asymmetric gait by tuning only the torque scale and delay of its output on the impaired limb. In this pilot study with four participants, Bayesian optimization converged in about 4\,min on average and reduced the mean left--right difference in peak hip flexion from $13.6^\circ$ to $2.9^\circ$, mainly by increasing flexion of the impaired limb. The converged parameters differed substantially between participants. These preliminary results support fast and straightforward torque adaptation as a practical way to individualize learned exoskeleton controllers and motivate a larger study in individuals with hemiparesis.

\section*{Acknowledgment}
This work was partially supported by NIDILRR Grant 90REGE0025-01-00 and NSF Award \#2524089.

\bibliographystyle{IEEEtran}
\bibliography{refs}

\end{document}